\documentclass[letterpaper]{article} 
\usepackage{aaai2027}  
\usepackage[hyphens]{url}  
\usepackage{graphicx} 
\usepackage{natbib}  
\usepackage{caption} 
\usepackage{algorithm}
\usepackage{algorithmic}

\usepackage{amsmath}
\usepackage{booktabs}
\usepackage{multirow}
\usepackage{threeparttable}
\usepackage{amssymb}
\usepackage{pifont}
\usepackage[most]{tcolorbox}
\newtcolorbox{simplegreybox}{
  colback=gray!10,
  colframe=black,
  boxrule=0.5pt,
  arc=4pt,
  left=5pt,
  right=5pt,
  top=5pt,
  bottom=5pt,
  before skip=10pt,
  after skip=10pt,
}

\usepackage{makecell}
\usepackage{xcolor}

\definecolor{aligned}{HTML}{A1C4D6}
\definecolor{mismatched}{HTML}{F6B09C}

\usepackage{newfloat}
\usepackage{listings}
\DeclareCaptionStyle{ruled}{labelfont=normalfont,labelsep=colon,strut=off} 
\floatstyle{ruled}
\newfloat{listing}{tb}{lst}{}
\floatname{listing}{Listing}

\usepackage{booktabs}

\title{SPOT: Feature Presence Guided Gradient Inversion Attacks on Healthcare Data}
\author{
    Yingying Huang\textsuperscript{\rm 1}\equalcontrib,
    Zirui Gong\textsuperscript{\rm 2}\equalcontrib, 
    Jianting Ning\textsuperscript{\rm 1, 3}\thanks{Corresponding author. J. Ning is also with the Faculty of Data Science, City University of Macau, Macau.},
    Min Luo\textsuperscript{\rm 1},
    Zongyang Zhang\textsuperscript{\rm 4},
    Leo Yu Zhang\textsuperscript{\rm 2}
}
\affiliations{
    \textsuperscript{\rm 1}School of Cyber Science and Engineering, Wuhan University, Wuhan, Hubei, China\\
    \textsuperscript{\rm 2}School of Information and Communication Technology, Griffith University, Gold Coast, Queensland, Australia\\
    \textsuperscript{\rm 3}School of Information Science and Engineering, Zhejiang Sci-Tech University, Hangzhou, Zhejiang, China\\
    \textsuperscript{\rm 4}Independent researcher\\
    yinghuang2233@gmail.com, z.gong@griffith.edu.au, jtning88@gmail.com, mluo@whu.edu.cn, zongyangzhang84@gmail.com, leo.zhang@griffith.edu.au
}

\begin{document}

\maketitle

\begin{abstract}
Gradient inversion attacks (GIAs) pose a serious privacy threat to federated learning (FL), as they enable an adversary to reconstruct private training data from shared gradients. However, most existing GIAs primarily focus on image data and overlook a critical privacy-sensitive application domain, i.e., clinical records of healthcare data. Unlike images, clinical records are often represented as high-dimensional, sparse, and discrete multi-hot vectors. The unique discrete nature of this data makes existing image-based optimization methods unsuitable for direct application. Existing attacks targeting this data type still suffer from two major limitations. Some methods fail under large batch sizes because the gradients of multiple samples become highly mixed. Others rely on auxiliary data to guide the reconstruction process, making their effectiveness highly dependent on the distributional similarity between the auxiliary data and the victim’s private data. These limitations make current methods unsuitable for practical FL scenarios. In this work, we demonstrate that existing studies still underestimate the privacy risks of FL over clinical multi-hot data by proposing a GIA that does not rely on auxiliary datasets and remains effective in large-batch scenarios. To achieve this, we first extract feature-level information from the shared gradients to identify which clinical features are likely to be present in the private batch. We then incorporate this information as structural constraints during optimization, thereby reducing the search space and improving the attack success rate. We conduct extensive experiments on real-world datasets across MLP and Transformer models, demonstrating that our attack achieves an overall improvement of 38.6\% over existing methods. Our goal is to highlight the underestimated privacy threat in this field and call for more principled and practical defense mechanisms for FL on healthcare data.
\end{abstract}

\begin{links}
    \link{Code}{https://github.com/HuangYing404/SPOT}
\end{links}

\section{Introduction}
Federated Learning (FL) \cite{mcmahan2017communication} is a distributed machine learning paradigm that enables multiple clients to collaboratively train a shared model without exposing their raw data. In a typical FL system, each client retains its private data locally and performs model training independently, while a central server coordinates the training process, aggregates the uploaded model updates, and maintains the global model \cite{li2020federated,gong2023agramplifier,gong2025not}. 
\begin{figure}[t]
    \centering

    \includegraphics[width=0.90\columnwidth]{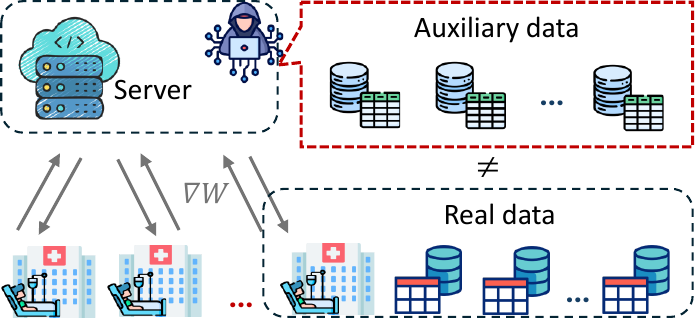}

    \begin{minipage}[b]{0.48\linewidth}
        \centering
        \includegraphics[width=\linewidth]{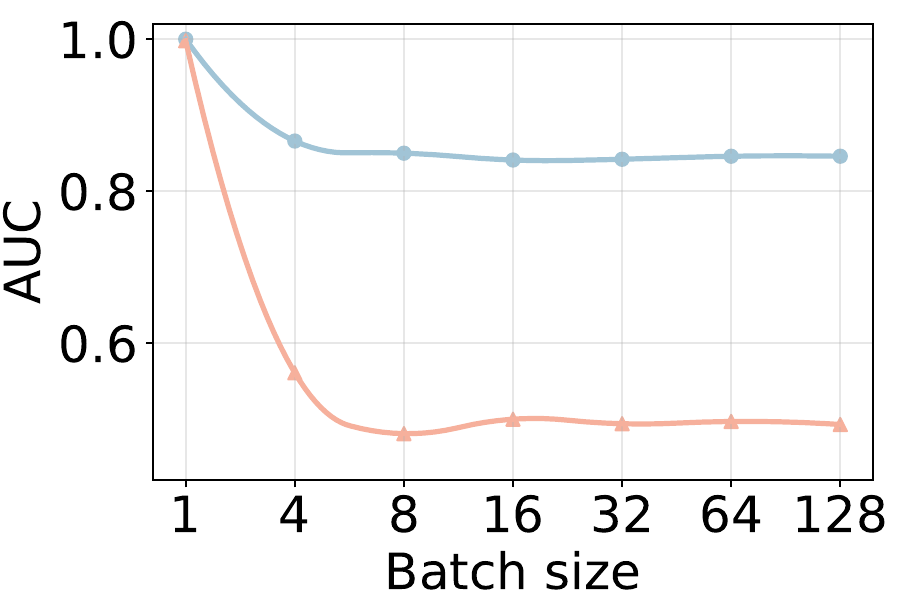}
        \vspace{2pt}
        \hspace*{1.6em} {\small (a) Diagnosis}
    \end{minipage}
    \hfill
    \begin{minipage}[b]{0.48\linewidth}
        \centering
        \includegraphics[width=\linewidth]{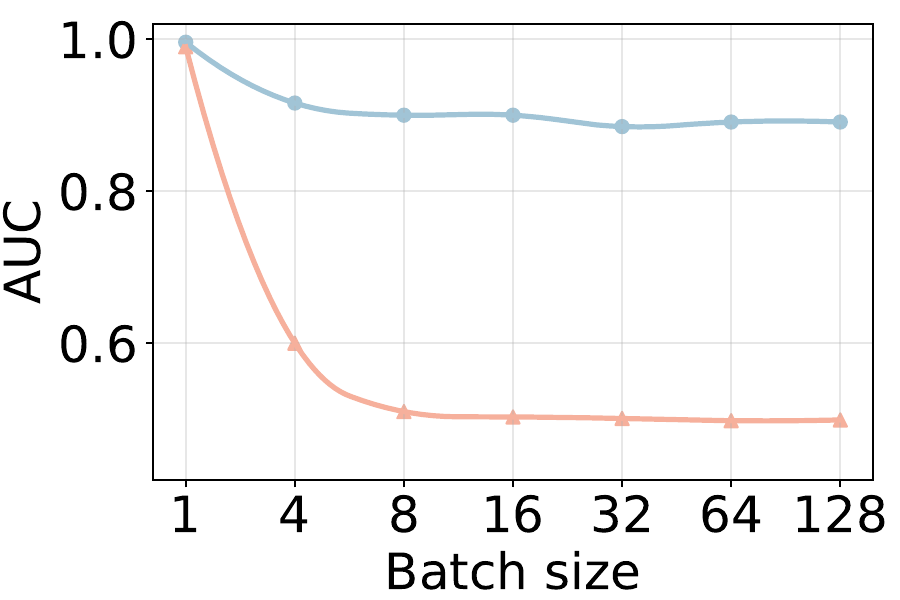}
        \vspace{2pt}
        \hspace*{1.6em} {\small (b) Procedure}
    \end{minipage}


    \caption{Impact of distribution mismatch on GraphLeak reconstruction. Reconstruction is evaluated across batch sizes under \textcolor{aligned}{distribution-aligned} and \textcolor{mismatched}{distribution-mismatched} settings. (a) Diagnosis-code reconstruction, recovering patients’ diagnosed conditions. (b) Procedure-code reconstruction, recovering patients’ recorded clinical procedures.}
    \label{fig:two_images}

\end{figure}
This privacy-preserving training paradigm is particularly useful and practical in healthcare, where data privacy is of paramount importance. In this domain, different hospitals often hold patient data locally, and due to stringent privacy regulations and data governance requirements \cite{brauneck2023federated}, directly sharing raw medical data across institutions is often infeasible. At the same time, healthcare providers are strongly motivated to collaboratively utilize distributed patient data to develop more accurate and robust clinical models. Therefore, FL  provides a promising solution for healthcare applications by enabling multiple institutions to jointly train a shared model while keeping patient data localized \cite{xu2021federated,nguyen2022federated,brauneck2023federated}.

However, recent studies have shown that shared gradients can leak sensitive information about the underlying training data, posing serious privacy risks \cite{zhu2019deep,geiping2020inverting,yin2021see,jeon2021gradient}. In particular, adversaries may exploit gradients to reconstruct training samples and labels, a class of attacks commonly known as \textit{Gradient Inversion Attacks} (GIA) \cite{fowlrobbing,wen2022fishing,zhao2024loki,carletti2025sok,du2025sok,carletti2026detectability,gong2026ares}.

Most existing GIAs have been developed and evaluated in image domains, where inputs are continuous and spatially structured. In contrast, data in recommendation systems \cite{wang2026embedding} and medical applications, such as electronic health records (EHRs), is often represented as high-dimensional, sparse, and discrete multi-hot vectors \cite{seymour2012electronic,cheng2016risk,ma2018risk,choi2017generating}. This input structure makes gradient-based reconstruction substantially more challenging. \textit{First}, sparsity means that only a small subset of features is active for each sample, while the majority of dimensions are zero and provide little useful reconstruction signal. \textit{Second}, unlike continuous image pixels, multi-hot features are binary and constrained to valid discrete feature indices. This discrete structure makes existing continuous optimization-based reconstruction methods difficult to apply directly and can substantially reduce their effectiveness.

A closely related recent work is GraphLeak \cite{zhang2024graphleak}, which performs gradient inversion attacks on multi-hot data by leveraging auxiliary medical knowledge. Specifically, GraphLeak first constructs a medical knowledge graph from feature co-occurrence statistics in an auxiliary dataset. For example, if the diagnosis code `Diabetes' frequently co-occurs with the diagnosis code `Hypertension', GraphLeak represents these features as strongly connected nodes in the graph. During reconstruction, the graph is incorporated as a regularization term in the gradient-matching objective, encouraging the recovered multi-hot records to contain medically plausible feature combinations rather than arbitrary isolated codes.

However, a major limitation of this method is its strong dependence on the distributional alignment between the auxiliary data and the victim’s training data. In particular, GraphLeak is effective only when the co-occurrence patterns of different features captured by the auxiliary knowledge graph are consistent with those in the victim dataset. This assumption can be difficult to satisfy in practice, as EHR distributions often vary across hospitals, patient populations, and clinical practices \cite{wiens2014study,agniel2018biases,koh2021wilds,zhang2022dense}. When distribution shift exists, the auxiliary knowledge graph may provide misleading structural guidance, thereby weakening the reconstruction attack. 
Figure~\ref{fig:two_images} (bottom) illustrates this limitation by comparing reconstruction performance under two settings: distribution-aligned and distribution-mismatched optimization. In the distribution-mismatched setting, the performance in recovering the input diagnosis and procedure codes, which represent patients’ diagnosed conditions and recorded clinical procedures, respectively, decreases substantially. Moreover, this degradation becomes increasingly pronounced as the batch size grows, indicating that GraphLeak’s reliance on auxiliary structural knowledge limits its robustness in practical large-batch and cross-institutional FL scenarios.

Identifying these limitations, in this work, we propose  \underline{S}parse-feature \underline{P}resence-guided \underline{O}ptimization a\underline{T}tack (SPOT), an effective gradient inversion attack that eliminates the reliance on auxiliary information, making it more practical for real-world FL scenarios. To achieve this goal, we first observe that shared gradients inherently encode information that can be used to infer whether individual features are present in the private training data. Based on this observation, we extract a feature presence matrix directly from the shared gradients, which captures the latent feature-level information among clinical attributes. We then incorporate this matrix as a structural constraint into the gradient-matching optimization process, substantially reducing the search space and improving the reconstruction efficiency and attack success rate. To evaluate the effectiveness of our attack, we conduct extensive experiments on both MLPs and Transformers, which are commonly used models to process healthcare data. Results demonstrate that our attack achieves an overall improvement of 38.6\% over existing methods. Our main contributions are summarized as follows:

\begin{itemize}
\item We observe that shared gradients inherently encode information that can be used to infer whether individual features are present in the private training data.

\item We introduce SPOT,  an effective gradient inversion attack that directly extracts a feature presence matrix from shared gradients and incorporates it into gradient matching as a structural constraint, eliminating the reliance on auxiliary information.

\item We conduct extensive experiments on real-world eICU and MIMIC-III datasets across various models, demonstrating that our attack achieves an overall improvement of 38.6\% over existing methods.

\end{itemize}

\section{Related Works}

\noindent \textbf{Gradient Inversion Attacks}. Zhu et al. \cite{zhu2019deep} were the first to propose reconstructing users' private data and ground-truth labels solely from shared gradients in federated learning. Zhao et al. \cite{zhao2020idlgimproveddeepleakage} found that attackers can directly infer the true labels by observing the signs of the shared gradients. Recent studies \cite{geiping2020inverting, yin2021see, fan2025boosting} have further advanced gradient inversion attacks by formulating and solving optimization problems in the image space, achieving consistent improvements in reconstruction performance.

TAG \cite{deng2021tag} combines Euclidean and Manhattan distances in a layer-wise gradient-matching objective to reconstruct private text from shared gradients of Transformer-based language models, including Transformers, BERT, and TinyBERT. It assigns greater weights to early layers and demonstrates stronger reconstruction performance under diverse weight initialization and pre-trained settings.

In the tabular data, optimization problems are notoriously difficult due to the mixture of discrete and continuous features. Tableak \cite{vero2022tableak} firstly leverage a softmax relaxation and pooled ensembling to solve the mixed discrete-continuous optimization problem. However, for discrete features, this method relies on the one-hot encoding constraint, which restricts activation to one value per categorical group. Therefore, it cannot be directly applied to multi-hot encoded data, which allows multiple positions to be activated simultaneously.

GraphLeak \cite{zhang2024graphleak} improves the reconstruction performance of gradient inversion attacks in large-batch settings by using a knowledge graph constructed from only 5\% of the EHR dataset as prior information. However, its effectiveness depends heavily on the availability and quality of auxiliary data. In previously unseen medical settings, such prior information may be unavailable or distributionally mismatched, substantially limiting the practical applicability of the attack.

\noindent \textbf{Defenses Against Gradient Inversion Attacks}.
Differential Privacy (DP) \cite{geyer2017differentially}  protects client data by adding random noise to the gradients before they are shared with the server. Gradient quantization compresses data by reducing the precision of client
gradients, while gradient sparsification only transmits the most important part of the gradient and sets the rest to zero \cite{yue2023gradient,xue2024revisiting}. Secure aggregation \cite{bonawitz2017practical} allows the central server to calculate the sum or average of the gradients of multiple clients while ensuring that the server cannot obtain the gradient updates of any single client.


\section{Methodology}

\subsection{Threat Model}
We assume that the central server acts as an \textit{honest-but-curious} adversary. The server faithfully follows the FL protocol, honestly receives and processes model updates uploaded by clients, while attempting to infer and reconstruct clients’ private training data from the shared gradients. Unlike prior work \cite{zhang2024graphleak}, we assume that the adversary does not have access to auxiliary data that follows the same distribution as the clients’ private data.

\subsection{Challenges \& Motivation}
\noindent\textbf{Challenges.}
Clinical records are commonly represented as high-dimensional, sparse, and discrete multi-hot vectors, which introduce two major challenges for launching effective GIAs.
First, clinical multi-hot records are highly sparse, where most feature dimensions are inactive (i.e., zero), while only a small fraction of features are activated in each record. This extreme sparsity limits the amount of informative signals available for guiding the gradient-matching optimization. 
Second, the discrete nature of clinical records is incompatible with conventional continuous gradient-matching optimization. Each feature dimension takes a binary value, i.e., $x_{i,k}\in\{0,1\}$, whereas existing gradient inversion attacks typically optimize reconstructed inputs in a continuous Euclidean space. Although continuous relaxation enables differentiable optimization, the resulting variables may deviate from valid multi-hot representations. These challenges become more pronounced as the feature dimension and batch size increase.

\begin{figure}[t]
    \centering
\includegraphics[width=0.95\columnwidth]{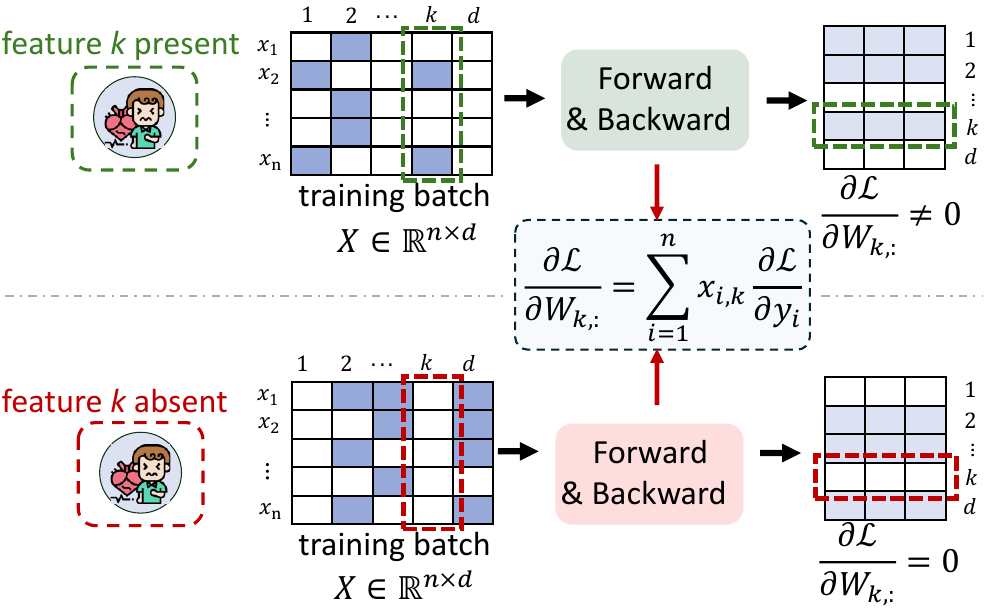}
    \caption{The first model layer exposes feature-level information about which input features are present in the private data $X$.}
    \label{fig: motivation}

\end{figure}

\noindent\textbf{Motivation.}
To address these challenges, we investigate whether the shared gradients contain information that can further constrain the reconstruction space for gradient matching. Our key observation is that the gradients of the first linear layer reveal feature-level information about which input features are present in the private training batch.
As shown in Figure \ref{fig: motivation}, consider the first linear layer of an MLP, whose forward computation is
$Y = XW + b$,
where $X\in\mathbb{R}^{n\times d}$ denotes a batch of $n$ multi-hot records, each with $d$ dimensional features. For the $k$-th input feature, the corresponding weight gradient is thus 
\begin{equation}
\frac{\partial \mathcal{L}}{\partial W_{k,:}}
=\sum_{i=1}^{n}
x_{i,k}
\frac{\partial \mathcal{L}}{\partial y_i}.
\label{eq:eq1}
\end{equation}
Because $x_{i,k}\in\{0,1\}$, if feature $k$ is absent from every sample in the batch, then $x_{i,k}=0$ for all $i$, and the corresponding gradient row must be zero.
This relationship enables the attacker to infer feature presence from the shared gradients. In particular, a nonzero gradient row indicates that the corresponding feature is present in at least one record in the training batch, under a mild non-degeneracy assumption. Empirical verification of these details is presented in \emph{Experimental Results} Section\ref{section:er}. The inferred feature-presence information can then be used to restrict the candidate feature space and guide the subsequent gradient-matching optimization.

\begin{figure*}[t]
\centering
\includegraphics[width=0.9\textwidth]{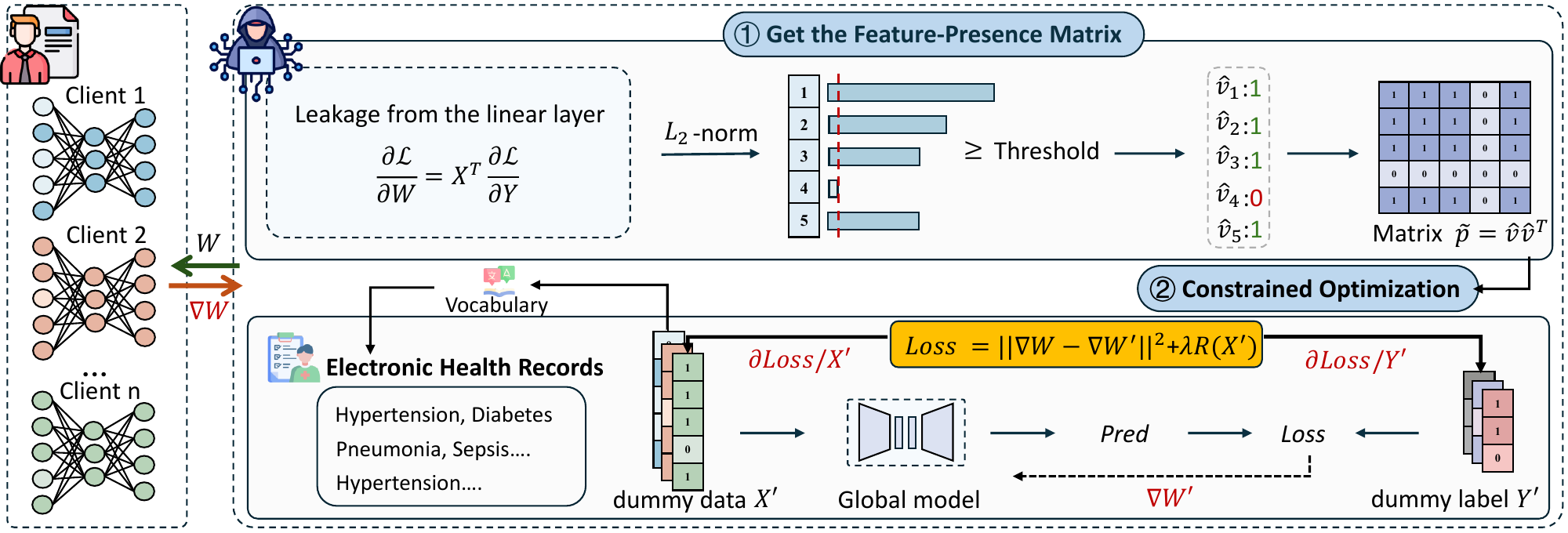} 
\caption{Overall framework. The upper-right part shows how the attacker constructs a feature-presence matrix, while the lower-right part shows record reconstruction. Starting from randomly initialized dummy data, the attack jointly optimizes two objectives: matching the shared gradients and matching feature presence. The recovered continuous values are finally mapped back to discrete medical codes through a vocabulary. }
\label{fig2}
\end{figure*}

\subsection{Method Overview}
Our method consists of two main stages, as illustrated in Figure~\ref{fig2}. In the first stage, we analytically extract feature-presence information from the shared gradients by exploiting the input-feature leakage of the model’s first linear layer. 
Since healthcare data are commonly modeled using MLPs and Transformers, we evaluate our gradient inversion attack on both architectures to verify the generalizability of this attack across dominant healthcare modeling architectures.
For MLPs, this information is derived from the gradients of the first linear layer, which directly reveal whether individual input features contribute to the model update. For Transformers, it is inferred from the gradients of the learnable embedding layer, where the multi-hot input is first linearly mapped to feature embeddings. The extracted feature-level information is then organized into a Feature-Presence Matrix $\mathbf{P}$. 
In the second stage, we use the Feature-Presence Matrix to constrain gradient matching. We optimize dummy records so that their induced gradients match the observed ground-truth gradients, while restricting the candidate features to those identified in the first stage. This process recovers the feature-presence pattern of the private training input, revealing which features are present.

\subsection{Feature-Presence Matrix}
\label{section:fpm}
Building on the motivating observation in Eq.~\eqref{eq:eq1}, we now formalize how feature-presence information is encoded in gradients across different model architectures. We consider the first linear layer of an MLP and the learnable embedding layer of a Transformer. Although these components appear in different architectures, they are all linear projections of private input representations and therefore share the gradient structure characterized by Eq.~\eqref{eq:eq1}. We next derive this shared structure for a generic linear projection.

\noindent \textbf{Leakage from the linear layer}. We consider the first fully connected (FC) layer of a model trained by a client, whose parameters consist of a weight matrix $W \in \mathbb{R}^{d \times h}$ and a bias vector $b \in \mathbb{R}^h$. Let the input be $X \in \mathbb{R}^{n \times d}$, where $n$ is the batch size and $d$ is the feature size. The corresponding output $Y$ is then given by the forward pass as $Y = XW + b$. The gradient of the loss $\mathcal{L}$ with respect to the weights is

\begin{equation}
\frac{\partial \mathcal{L}}{\partial W} = X^T \frac{\partial \mathcal{L}}{\partial Y}.
\label{eq:eq2} 
\end{equation}
When training on a single sample, where $X$ reduces to a row vector $x \in \mathbb{R}^{1 \times d}$, we have $\frac{\partial \mathcal{L}}{\partial b} = \frac{\partial \mathcal{L}}{\partial Y} \frac{\partial Y}{\partial b} = \frac{\partial \mathcal{L}}{\partial Y}$ since $\frac{\partial Y}{\partial b}$ is the identity matrix. The weight gradient in Eq.~\eqref{eq:eq2} thus reduces to the outer product 
\begin{equation}
\frac{\partial \mathcal{L}}{\partial W} = x^T \frac{\partial \mathcal{L}}{\partial b}.
\label{eq:eq3} 
\end{equation} 
Consequently, the input can be explicitly reconstructed via
\begin{equation}
x^\top = \frac{\partial \mathcal{L}}{\partial W} \oslash \frac{\partial \mathcal{L}}{\partial b},
\label{eq:eq4} 
\end{equation}
where $\oslash$ denotes entry-wise division. Specifically, each column of $\frac{\partial \mathcal{L}}{\partial W}$ is a scaled version of $x^\top$, with scaling factors given by the respective elements of $\frac{\partial \mathcal{L}}{\partial b}$.
 
When the batch contains $n$ samples, the weight gradient in Eq.~\eqref{eq:eq2} can be decomposed into the sum of per-sample gradients:
\begin{equation}
\frac{\partial \mathcal{L}}{\partial W} = \sum_{i=1}^{n} \left( x_i^T \cdot \frac{\partial \mathcal{L}}{\partial y_i} \right),
\label{eq:eq5} %
\end{equation}
where $x_i \in \mathbb{R}^{1 \times d}$ and $y_i \in \mathbb{R}^{1 \times h}$ denote the input vector and the pre-activation output of the $i$-th sample, respectively. Each term in the summation represents an outer product of the sample's input and its corresponding output gradient.

For a batch of $n$ samples, the aggregated gradient generally does not uniquely determine any individual input $x_i$. Nevertheless, it reflects the aggregate contributions of the input features to the gradient. For a summed batch loss, the gradient with respect to the weights connected to the $k$-th input feature is given by Eq.~\eqref{eq:eq1}. Thus, if the $k$-th feature is absent from every sample in the input, i.e., $x_{i,k} = 0$ for all $i$, the corresponding data loss gradient is exactly zero. Conversely, a nonzero gradient row certifies that the feature is present in at least one sample of the training batch.
 
To exploit and quantify this feature-presence leakage, the adversary constructs a binary feature-presence indicator vector $\hat{{v}} = [\hat{v}_1, \hat{v}_2, \dots, \hat{v}_d]^\top \in \{0, 1\}^d$. Specifically, the inferred presence of the $k$-th feature, denoted by $\hat{v}_k$, is determined by thresholding the $L_2$-norm of the corresponding gradient row:
\begin{equation}
\hat{v}_k = \begin{cases} 1, & {\left\Vert{} \frac{\partial \mathcal{L}}{\partial W_{k, :}} \right\Vert{}}_2 >  \tau,
\\ 
0, & \text{else}, \end{cases} \quad k = 1, 2, \dots, d.
\label{eq:eq8}
\end{equation}
We set $\tau=0$ in the noiseless setting. In the presence of numerical errors or other sources of noise, $\tau$ can be set to a small positive value to improve robustness.
Based on this indicator vector, we construct the binary feature presence matrix
\begin{equation}
\widetilde{\mathbf{P}} = \hat{{v}} \hat{{v}}^T.
\label{eq:eq9} %
\end{equation}
$\widetilde{\mathbf{P}}_{ij} = 1$ if and only if features $i$ and $j$ are both inferred to be present in the current input. In particular, the diagonal entry $\widetilde{\mathbf{P}}_{ii}$ indicates the inferred presence of feature $i$. To maintain a consistent scale across inputs with different numbers of inferred features, we normalize the matrix as
\begin{equation}
\mathbf{P} = \frac{\widetilde{\mathbf{P}}}{\sum_{i,j} \widetilde{\mathbf{P}}_{ij} + \epsilon},
\label{eq:eq10} 
\end{equation}
where $\epsilon > 0$ prevents division by zero.

\begin{simplegreybox}
\textbf{Remark}. If the $k$-th feature is absent from the current input, its corresponding gradient row is exactly zero. Conversely, suppose that whenever the feature is present, at least one of its per-sample gradient contributions is nonzero, and that these contributions satisfy a non-degeneracy condition under which their sum equals zero with probability zero. Under these assumptions, a zero gradient row implies that the corresponding feature is absent from the input.
\end{simplegreybox}

\subsection{Constrained Optimization}
To guide the optimization process and improve its stability in high-dimensional sparse spaces, we construct a feature-presence objective. Specifically, for any pair of reconstructed samples $(x'_i, x'_j)$ in the current input $X'$, we define the pairwise matching objective as
\begin{equation}
\mathcal{R}(x'_i, x'_j) = -x'_i \mathbf{P} {x'_j}^T. 
\label{eq:eq11} 
\end{equation}
Here, $x'_i$ and $x'_j$ denote the $i$-th and $j$-th reconstructed samples. For each pair of reconstructed samples, $\mathcal{R}(x'_i, x'_j)$ measures their pairwise structural alignment with the batch-level feature presence pattern encoded by $P$. Minimizing $\mathcal{R}(x'_i, x'_j)$ maximizes this relational projection, encouraging supported feature dimensions to be jointly activated across the reconstructed batch and thereby aligning the reconstruction with the feature-support structure inferred from the shared gradients. Moreover, because the rows and columns of $P$ corresponding to inferred-absent features are zero, this objective introduces no additional gradient on those feature dimensions. 

Averaging the penalty across all reconstructed sample pairs in the batch $X'$, we define the overall feature-presence objective as
\begin{equation}
\mathcal{R}(X') = \frac{1}{n^2} \sum_{i=1}^{n} \sum_{j=1}^{n} \mathcal{R}(x'_i, x'_j). 
\label{eq:eq12} 
\end{equation}

\noindent \textbf{Formulate the Final Optimization Problem}. To achieve accurate reconstruction, we jointly optimize the gradient-matching objective and the feature-presence objective. The gradient-matching objective forces the gradients generated by the reconstructed data to approximate the true gradients shared by the client, while the feature-presence objective constrains the reconstructed samples to follow the underlying feature-presence patterns. Based on Eq.~\eqref{eq:eq12}, the final optimization problem is formulated as
\begin{equation}
X^*, Y^* = \arg\min_{X', Y'} \left( {\|\nabla W -\nabla W'\|^2} \right) + \lambda \mathcal{R}(X')),
\label{eq:eq13}
\end{equation}
where $\nabla W$ is the true gradient shared by the client, $\nabla W'$ is the gradient calculated using the dummy data $(X', Y')$ on the same model, and $\lambda$ is the weighting factor. Notably, the label variable $Y'$ is optimized jointly with the dummy input $X'$ during the gradient-matching process. As the optimization proceeds, $Y'$ is iteratively updated according to the discrepancy between the true gradient $\nabla W$ and the dummy gradient $\nabla W'$. 

In multi-hot encoding, the value of each feature dimension is inherently a discrete 0 or 1. However, solving directly within a discrete space renders the objective function non-differentiable, making it difficult to optimize using gradient-based methods. To address this, we apply a sigmoid activation to the reconstructed variables, performing a continuous relaxation into the $(0, 1)$ interval. This allows the numerical value of each dimension to be interpreted as the probability of the corresponding category being activated. 



\begin{table*}[t]
\centering
\footnotesize
\resizebox{1\textwidth}{!}{
\begin{tabular}{lc|c|ccccc}
\toprule
Datasets & Models & Batch & DLG  & IG & TAG & GraphLeak  & \textbf{SPOT (Ours)} \\
\midrule

\multirow{6}{*}{MIMIC-III (Diagnosis)}
& \multirow{3}{*}{MLP}
& 32   & 0.503 ± 0.0136 & 0.718 ± 0.0203 &  0.733 ± 0.0249 & 0.494 ± 0.0090 & \textbf{0.929 ± 0.0055}\\
& & 64 & 0.502 ± 0.0121 & 0.702 ± 0.0265 & 0.633 ± 0.0232 & 0.497 ± 0.0062 & \textbf{0.889 ± 0.0072} \\
& & 128  & 0.498 ± 0.0056 & 0.698 ± 0.0181 & 0.557 ± 0.0155 & 0.493 ± 0.0064 & \textbf{0.834 ± 0.0053}\\

\cmidrule(lr){2-8}
 & \multirow{3}{*}{Transformer}
& 32  & 0.503 ± 0.0131 & 0.552 ± 0.0225 & 0.619 ± 0.0132 & 0.494 ± 0.0041 & \textbf{0.933 ± 0.0035}  \\
& & 48 & 0.506 ± 0.0062 & 0.529 ± 0.0113 & 0.625 ± 0.0194 & 0.491 ± 0.0017 & \textbf{0.910 ± 0.0059}  \\
& & 64 & 0.498 ± 0.0090 & 0.521 ± 0.0136 & 0.594 ± 0.0134 & 0.490 ± 0.0027 & \textbf{0.895 ± 0.0051}  \\

\midrule

\multirow{6}{*}{MIMIC-III (Procedure)}

& \multirow{3}{*}{MLP}
& 32   & 0.491 ± 0.0284& 0.752 ± 0.0416 &  0.733 ± 0.0453 & 0.501 ± 0.0200 & \textbf{0.973 ± 0.0028}\\
& & 64 & 0.499 ± 0.0159& 0.728 ± 0.0374 & 0.648 ± 0.0238  & 0.498 ± 0.0159 & \textbf{0.956 ± 0.0034}\\
& & 128  & 0.501 ± 0.0150 & 0.715 ± 0.0231 & 0.564 ± 0.0269  &  0.499 ± 0.0092 & \textbf{0.930 ± 0.0063}\\

\cmidrule(lr){2-8}
& \multirow{3}{*}{Transformer}
& 32  & 0.492 ± 0.0206 & 0.572 ± 0.0117 & 0.627 ± 0.0413 & 0.478 ± 0.0230 & \textbf{0.972 ± 0.0069}  \\
& & 48 & 0.497 ± 0.0143 & 0.543 ± 0.0140 & 0.609 ± 0.0293 & 0.476 ± 0.0195 & \textbf{0.966 ± 0.0044}  \\
& & 64 & 0.500 ± 0.0153 & 0.541 ± 0.0224 & 0.622 ± 0.0183 & 0.486 ± 0.0045 & \textbf{0.957 ± 0.0030}  \\

\midrule

\multirow{6}{*}{eICU (Diagnosis)}
& \multirow{3}{*}{MLP}
& 32  & 0.504 ± 0.0035 & 0.615 ± 0.0367 & 0.863 ± 0.0326 & 0.548 ± 0.0068 & \textbf{0.940 ± 0.0024}\\
& & 64 & 0.501 ± 0.0016 & 0.590 ± 0.0257 & 0.735 ± 0.0337 & 0.551 ± 0.0075 & \textbf{0.914 ± 0.0040}\\
& & 128 & 0.501 ± 0.0023 & 0.572 ± 0.0253 &  0.626 ± 0.0230 & 0.549 ± 0.0054 & \textbf{0.886 ± 0.0072}\\

\cmidrule(lr){2-8}
  & \multirow{3}{*}{Transformer}
& 32  & 0.520 ± 0.0084 & 0.549 ± 0.0602 & 0.667 ± 0.0883 & 0.549 ± 0.0077 & \textbf{0.940 ± 0.0035}  \\
& & 48 &  0.516 ± 0.0144 & 0.538 ± 0.0178 & 0.636 ± 0.0256 & 0.550 ± 0.0099 & \textbf{0.926 ± 0.0037}  \\
& & 64 & 0.514 ± 0.0126 & 0.540 ± 0.0370 & 0.590 ± 0.0131 & 0.550 ± 0.0082 & \textbf{0.915 ± 0.0034}  \\

\bottomrule
\end{tabular}
}
\caption{The attack success rate against MLP and Transformer with different batch sizes to recover the patient’s diagnosis and treatment procedure on the MIMIC-III dataset and the patient’s diagnosis on the eICU dataset. Attack performance is measured by AUC, where higher values indicate better performance.}
\label{tab:main_auc}
\end{table*}

\section{Experiments}
\noindent \textbf{Datasets and Models}. We conduct evaluations of gradient inversion attack algorithms on two publicly-available EHRs datasets: eICU \cite{pollard2018eicu} and MIMIC-III \cite{johnson2016mimic}. We formulate medication recommendation as a prediction task on MIMIC-III, using diagnosis and procedure information as input features and medications as the target labels. The vocabulary sizes for diagnoses, procedures, and medications are 1,958, 1,430, and 131, respectively. We conduct a binary in-hospital mortality prediction task on the eICU dataset, where the objective is to predict whether a patient dies during hospitalization. We use admission diagnoses as input features, with in-hospital mortality as the target label. For the eICU dataset, the vocabulary size for diagnoses is 429, and the maximum number of visits is set to 50.
We implement the gradient inversion attack algorithms on both a three-layer MLP and a standard Transformer.

\noindent \textbf{Compared Attacks}.
We compare our methods with several baseline methods including DLG \cite{zhu2019deep}, IG \cite{geiping2020inverting}, TAG \cite{deng2021tag}, Graphleak \cite{zhang2024graphleak}. For IG, we use cosine gradient matching without the TV regularizer, since multi-hot features lack spatial structure. For GraphLeak, to ensure a fair comparison under our threat model, we use synthetic data to construct the knowledge graph and initialize and guide the entire reconstruction process. Additional technical details regarding this synthetic data generation process are provided in Appendix A. Each experiment was repeated five times using different random seeds, and the mean and standard deviation of the results are reported. Following \cite{zhang2024graphleak}, we use AUC as the primary evaluation metric to ensure comparability, with higher values indicating better performance. 

\noindent \textbf{Evaluated Defenses}. We perform attacks on various gradient defense schemes, including  gradient quantization and gradient sparsification \cite{yue2023gradient,xue2024revisiting}. 

\subsection{Experimental Results}
\label{section:er}
\noindent \textbf{Performance Comparison}. Table \ref{tab:main_auc} presents the attack performance of the different methods on the MIMIC-III and eICU datasets. Across all datasets and batch sizes, our method consistently achieves the best performance, yielding an average relative improvement of 38.6\% over the strongest baseline in each of the 18 experimental settings. In particular, the proposed method consistently maintains its superiority even under large batch sizes. Since the training data in MIMIC-III include both diagnosis and procedure information, we report the results on these two types of input features separately. Unlike prior attacks that analytically recover a single class label \cite{zhao2020idlgimproveddeepleakage}, our method relies solely on gradient-based optimization to jointly recover the input and label variables.
For the multi-label prediction task on MIMIC-III, our attack achieves mean AUCs of at least 88\% without access to ground-truth labels. Furthermore, on the eICU in-hospital mortality prediction task with binary labels, our method remains effective. 
In Appendix B, we report F1 scores to evaluate patient-level recovery performance. 

\begin{figure}[t]
    \centering
    \includegraphics[width=\linewidth]{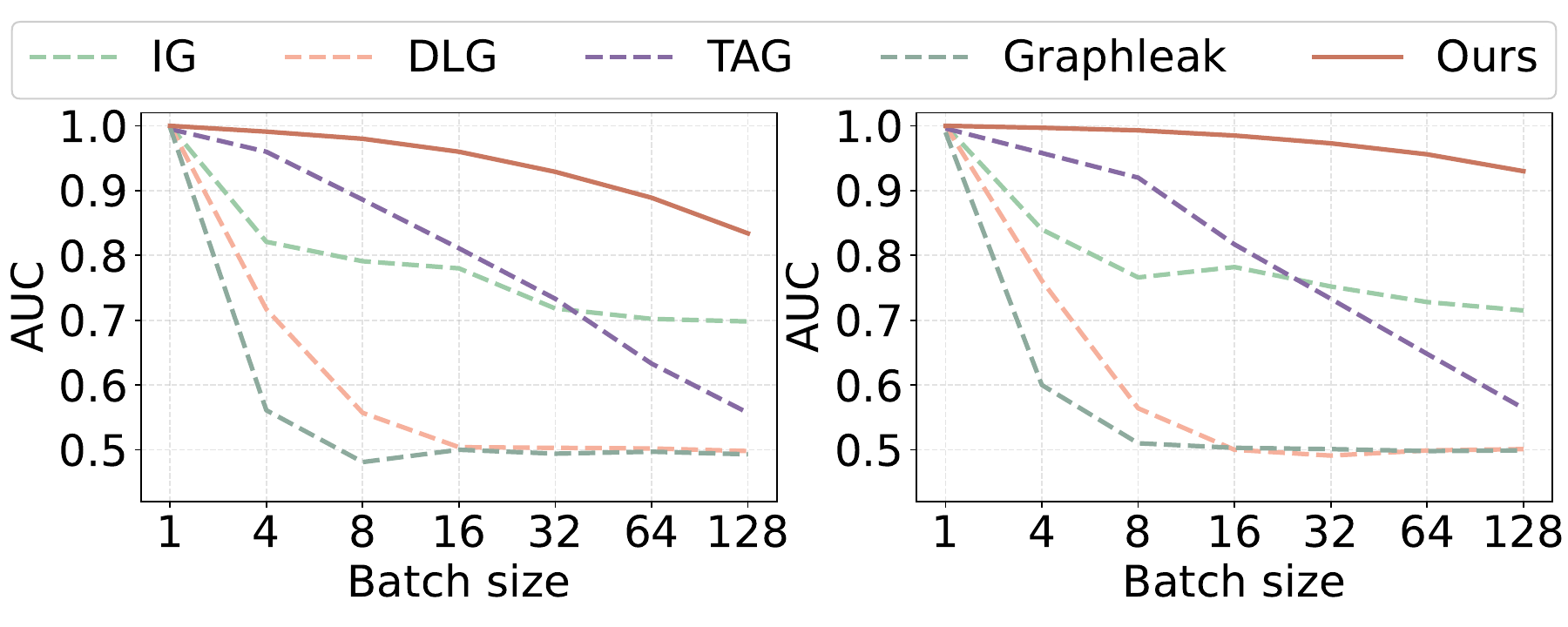}
    
    \hbox to \linewidth{%
    \hspace*{0.04\linewidth}
    \hbox to 0.5\linewidth{%
        \hfil{\small (a) Diagnosis}\hfil
    }%
    \hbox to 0.5\linewidth{%
        \hfil{\small (b) Procedure}\hfil
    }%
    \hspace*{-0.02\linewidth}
    }
    
    \caption{Attack performance of different methods on the MIMIC-III dataset on MLP-based networks with varying batch sizes.}
    \label{fig:mlp_comparison}
\end{figure}

Unlike other methods which solely optimize the shared gradient matching objective, SPOT introduces a constrained optimization framework that jointly minimizes the discrepancy between shared gradients and feature presence patterns. The additional feature-level constraint provides effective structural guidance during reconstruction, reducing the ambiguity of the optimization space and preventing spurious feature activations. As shown in Figure \ref{fig:mlp_comparison}, our approach consistently outperforms others across different batch sizes, achieving higher recovery AUC values. Moreover, as the batch size increases, the performance of SPOT decreases, but it degrades at a much slower rate than baseline methods, maintaining a high recovery AUC even at a batch size of 128. Our method can also be effectively applied to larger batch sizes, maintaining stable performance across batch sizes of 256, 512 and 1024, with an average AUC of 78.0\%. Detailed results for MLP-based networks on the MIMIC-III and eICU datasets are provided in Appendix C. 



    
    

\begin{table}[t]
\centering
\resizebox{\columnwidth}{!}{
\begin{tabular}{c| c| c c}
\toprule
Network & Batch size & \makecell[c]{GraphLeak\\(Distribution-aligned)} & \textbf{SPOT (Ours)} \\
\midrule
\multirow{3}{*}{MLP} 
& 32 & 0.842 ± 0.0106 & \textbf{0.929 ± 0.0055} \\
& 64 & 0.846 ± 0.0072 & \textbf{0.889 ± 0.0072}\\
& 128 & \textbf{0.846 ± 0.0031} & 0.834 ± 0.0053 \\
\midrule
\multirow{3}{*}{Transformer} 
& 32 & 0.840 ± 0.0094 & \textbf{0.933 ± 0.0035} \\
& 48 & 0.841 ± 0.0067 & \textbf{0.910 ± 0.0059} \\
& 64 & 0.839 ± 0.0055 & \textbf{0.895 ± 0.0051} \\

\midrule
\multirow{3}{*}{MLP} 
& 32 & 0.885 ± 0.0217 & \textbf{0.973 ± 0.0028} \\
& 64 & 0.891 ± 0.0120 & \textbf{0.956 ± 0.0034}\\
& 128 & 0.891 ± 0.0098 & \textbf{0.930 ± 0.0063} \\

\midrule
\multirow{3}{*}{Transformer} 
& 32 & 0.875 ± 0.0234 & \textbf{0.972 ± 0.0069} \\
& 48 & 0.874 ± 0.0190 & \textbf{0.966 ± 0.0044} \\
& 64 & 0.869 ± 0.0222 & \textbf{0.957 ± 0.0030} \\

\bottomrule
\end{tabular}}
\caption{AUC Comparison of GraphLeak (Distribution-aligned) and Ours on the MIMIC-III dataset.}
\label{tab:real_kg_mimic_diag}
\end{table}

We additionally compare our method with GraphLeak with a stronger assumption: GraphLeak’s knowledge graph is constructed using an auxiliary dataset drawn from the same distribution as the private training data. As shown in Table~\ref{tab:real_kg_mimic_diag}, our method outperforms GraphLeak in most settings, achieving an average AUC improvement of \(7.8\%\) across all evaluated configurations. Notably, this comparison favors GraphLeak by minimizing the distribution gap between its auxiliary and private data. Nevertheless, the auxiliary dataset must remain strictly disjoint from the private training set; otherwise, it could directly expose private training records. Consequently, some mismatch may persist even when the two datasets follow the same distribution. In contrast, our method extracts feature-presence information directly from the gradients of the current private batch, providing more precise and batch-specific guidance for reconstruction. This advantage enables our method to outperform GraphLeak without relying on any auxiliary data.



    
        
        
    

\begin{figure}[t]
    \centering

    \begin{minipage}[b]{0.48\linewidth}
        \centering
        \includegraphics[width=\linewidth]{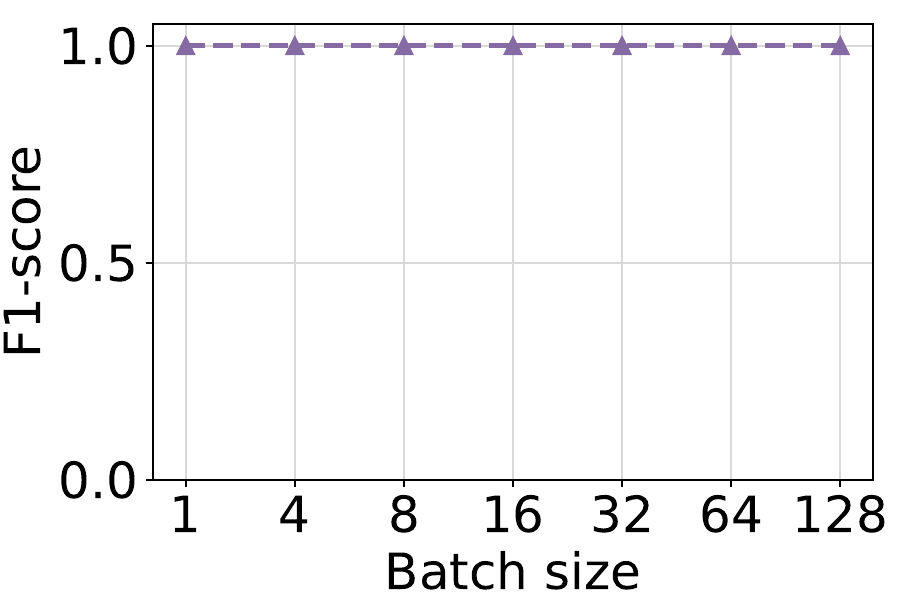}

\hspace*{1.6em}
       {\small  (a) MIMIC-III}
    \end{minipage}
    \hfill
    \begin{minipage}[b]{0.48\linewidth}
        \centering
        \includegraphics[width=\linewidth]{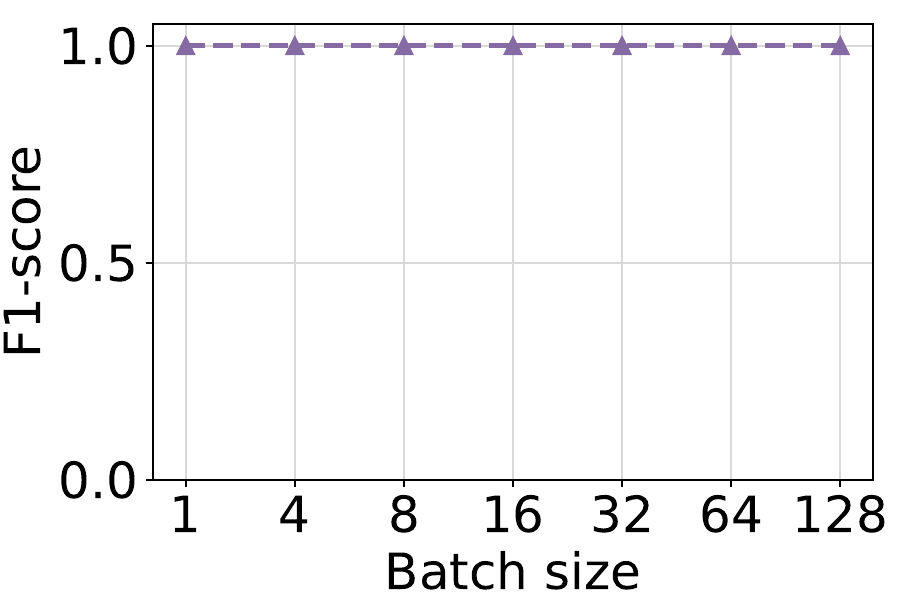}
\hspace*{1.6em}
        {\small  (b) eICU}
    \end{minipage}

    \caption{F1 score between the inferred feature-presence vector $\hat{v}$ and its ground-truth counterpart $v$  across different batch sizes on the MIMIC and eICU datasets.}
    \label{fig:ac-comparison}
\end{figure}

\noindent \textbf{Effect of Feature-Presence Indicator}. To evaluate the ability of the indicator defined in Eq.~\eqref{eq:eq8} to identify the features present in the input, we compare the inferred feature-presence vector $\hat{v}$ with its ground-truth counterpart $v$ using the F1 score. As shown by the purple curves in Figure \ref{fig:ac-comparison}, the proposed indicator achieves F1 scores close to 1.0 across all evaluated batch sizes on both datasets. This demonstrates that the proposed indicator can faithfully recover the feature-presence information. 

\subsection{Performance Under Different Defenses}
We evaluate the robustness of our attack against gradient quantization and gradient sparsification on the MIMIC-III dataset with a batch size of 32.

\begin{figure}[t]
    \centering
    
    \begin{minipage}[b]{0.48\linewidth}
        \centering
        \includegraphics[width=\linewidth]{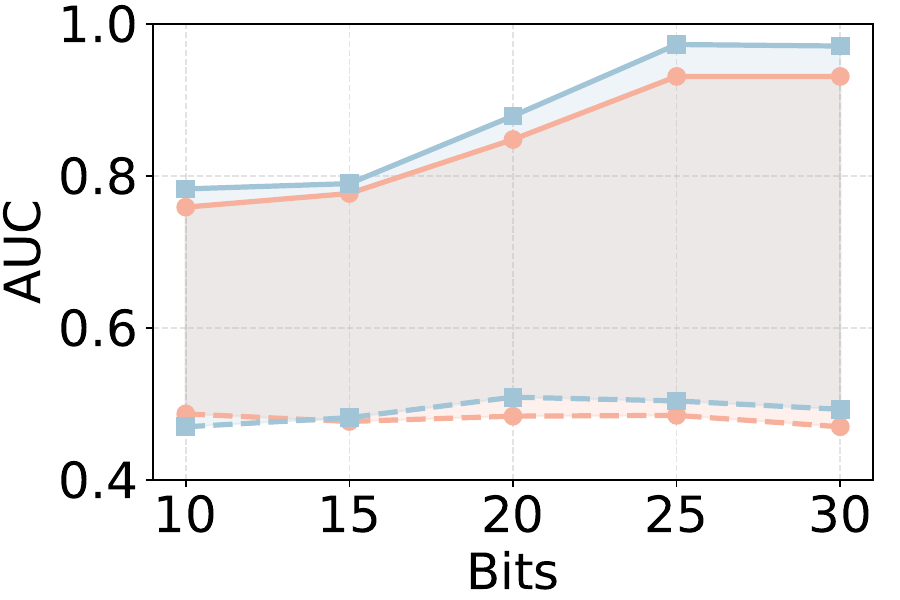}
        
        \vspace{2pt}
        \hspace*{1.6em} {\small (a) MLP}
    \end{minipage}
    \hfill
    \begin{minipage}[b]{0.48\linewidth}
        \centering
        \includegraphics[width=\linewidth]{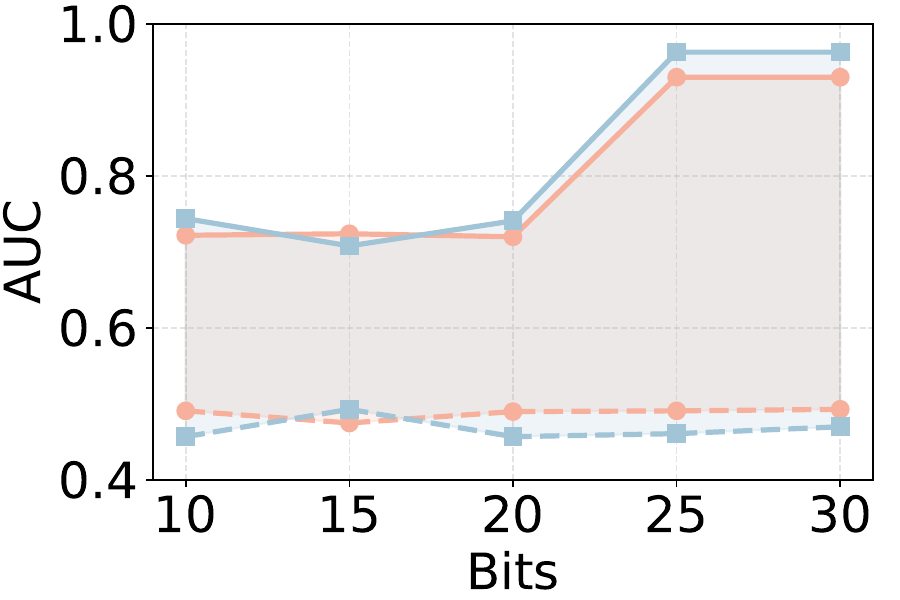}
        
        \vspace{2pt}
        \hspace*{1.6em} {\small (b) Transformer}
    \end{minipage}
    
    \caption{Our attack under gradient quantization defense.}
    \label{fig:gq-comparison}
\end{figure}

\noindent \textbf{Attack under Gradient Quantization}. As shown in Figure \ref{fig:gq-comparison}, our attack remains
effective under moderate gradient quantization. It achieves AUC above $0.9$ for both architectures at 25 bits or higher and retains an AUC of approximately $0.7$  even at 10 bits. Although quantization reduces the attack performance, these results show that quantization does not eliminate gradient leakage across all model architectures. 


\begin{figure}[t]
    \centering
    
    \begin{minipage}[b]{0.48\linewidth}
        \centering
        \includegraphics[width=\linewidth]{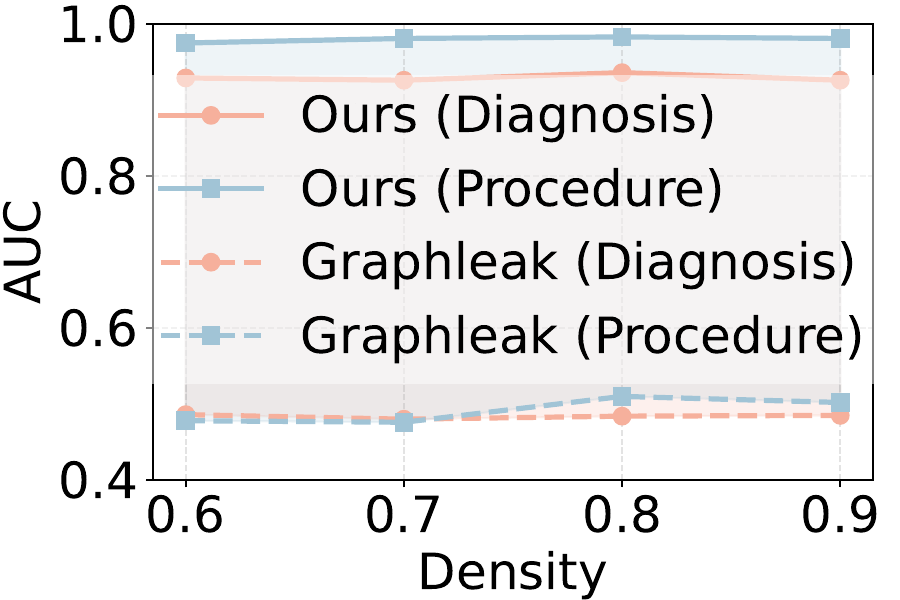}
        
        \vspace{2pt}
        \hspace*{1.6em} {\small (a) MLP}
    \end{minipage}
    \hfill
    \begin{minipage}[b]{0.48\linewidth}
        \centering
        \includegraphics[width=\linewidth]{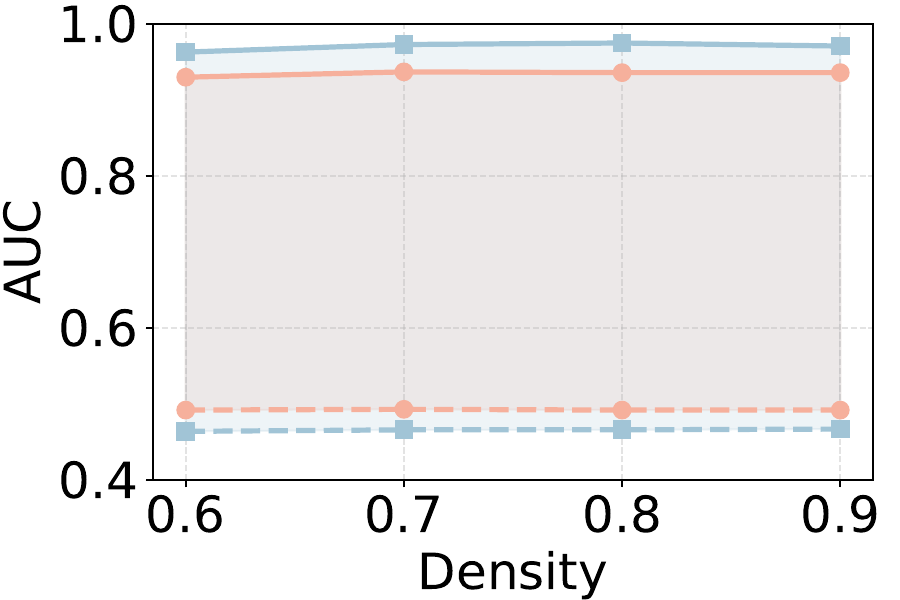}
        
        \vspace{2pt}
        \hspace*{1.6em} {\small (b) Transformer}
    \end{minipage}
    
    \caption{Our attack under gradient sparsification defense.}
    \label{fig:spa-comparison}
\end{figure}

\noindent \textbf{Attack under Gradient Sparsification}. Figure \ref{fig:spa-comparison} evaluates the sensitivity of our attack to gradient sparsification, where density denotes the fraction of gradient independently retained after sparsification. However, our method remains highly effective even under sparsification defense. In contrast, GraphLeak exhibits a more noticeable performance degradation, indicating that random gradient sparsification alone is insufficient to effectively mitigate our attack, and our method maintains stable performance across different sparsification levels for both MLP and Transformer architectures.

\section{Conclusion and Future Work}

In this work, we introduce SPOT, an effective gradient inversion attack that extracts feature-level information from shared gradients and incorporates it into the optimization process as a structural constraint. Experiments on the MIMIC-III and eICU healthcare datasets across diverse model architectures demonstrate that our method consistently improves attack performance, as measured by AUC, with particularly substantial gains in large-batch settings. We also  evaluate several defense strategies and confirm their effectiveness in mitigating reconstruction risks, thereby providing valuable insights into the development of more principled and practical defense mechanisms for FL on healthcare data. In the future, we also aim to extend our attack evaluation to sequential multi-hot data, addressing the current limitation of focusing solely on unordered sets of discrete features. 

\section{Acknowledgments}
Min Luo is supported by the National Natural Science Foundation of China (NSFC Grant No.U23A20302 and U26A2068). Jianting Ning is supported by the Science Foundation of Zhejiang Sci-Tech University under Grant No. 26222227-Y and the Program of Zhejiang Key Laboratory of Digital Fashion and Data Governance (No. 2024E10049).




\bibliography{aaai2027}


\section{Appendix}

\subsection{A. Additional Introduction}
\label{A}
\textbf{Patient Record}. Taking MIMIC-III as an example, each patient record $x_i$ comprises three types of clinical features: diagnoses, procedures, and medications. Since a patient may be associated with multiple diagnoses, procedures, and medications, each feature type is represented using a multi-hot vector. Specifically, the patient representation is defined as $x_i$ where $x_i^{(m)} \in \{0, 1\}^{\vert{}C_m\vert{}}, m \in \{\text{diag}, \text{proc}, \text{med}\}.$ Here, $C_m$ denotes the vocabulary of all possible clinical codes for feature type $m$, and $\vert{}C_m\vert{}$ is its vocabulary size. The $j$-th element $x_{i,j}^{(m)} = 1$ indicates that the corresponding clinical code is present in patient record $i$, whereas $x_{i,j}^{(m)} = 0$ indicates its absence. Accordingly,$$1 \le \sum_{j=1}^{\vert{}C_m\vert{}} x_{i,j}^{(m)} \le \vert{}C_m\vert{}.$$ 

Unlike one-hot encoding, which permits only one active entry, multi-hot encoding allows multiple feature entries to be active (i.e., to have a value of $1$) simultaneously, thereby capturing the co-occurrence of diagnoses, procedures, and medications within the same patient record.

\noindent \textbf{Mismatched Auxiliary Data Setup}. In our empirical evaluation, we observe that GraphLeak (Zhang et al. 2024), relying on auxiliary medical knowledge graphs, suffers substantial performance degradation when facing distribution shifts. To simulate the distribution mismatch without altering the underlying data structure, we construct the distribution-mismatched auxiliary dataset $D_{\mathrm{shift}}$ based on the $D_{\mathrm{align}}$ aligned with the distribution of the real dataset via a sparsity-preserving randomization process.

In clinical multi-hot encoded data, feature sparsity often varies significantly across individual patient records. To avoid introducing unnatural feature density, for each multi-hot encoded record $x_i \in D_{\mathrm{align}}$, we first accurately count the number of its active clinical codes, given by $c_i=\lVert x_i\rVert_0.$ Subsequently, we uniformly and randomly sample $c_i$ feature indices without replacement from the entire medical vocabulary, setting the corresponding positions to 1 and all others to 0, thereby generating a synthetic record $x_i^*\in D_{\mathrm{shift}}$. Through this process, $D_{\mathrm{shift}}$ and $D_{\mathrm{align}}$ share an identical sample-wise sparsity distribution. Meanwhile, because the locations of active features are uniformly randomized, the clinical co-occurrence patterns in the original data such as the frequent co-occurrence of `Diabetes' and `Hypertension' are disrupted. Therefore, this construction effectively isolates and examines the impact of distribution shifts in feature co-occurrence patterns while strictly controlling for confounding factors such as feature density.

This controlled experiment  shown in Table \ref{tab:real_kg_syn_diag} suggests that the performance degradation of GraphLeak primarily stems from  its strong
dependence on the distributional alignment between the auxiliary data and the victim’s training data. In contrast, we propose an effective gradient inversion attack that directly extracts a feature presence matrix from shared gradients and incorporates it into gradient matching as a structural constraint, eliminating the reliance on auxiliary information.

\begin{table}[t]
\centering
\resizebox{\columnwidth}{!}{
\begin{tabular}{c|c|cc}
\toprule
Network & Batch size & Distribution-aligned & Distribution-mismatched \\
\midrule

\multirow{3}{*}{MLP}
& 32  & 0.842 $\pm$ 0.0106 & 0.494 $\pm$ 0.0090 \\
& 64  & 0.846 $\pm$ 0.0072 & 0.497 $\pm$ 0.0062 \\
& 128 & 0.846 $\pm$ 0.0031 & 0.493 $\pm$ 0.0064 \\

\midrule
\multirow{3}{*}{Transformer}
& 32 & 0.840 $\pm$ 0.0094 & 0.494 $\pm$ 0.0041 \\
& 48 & 0.841 $\pm$ 0.0067 & 0.491 $\pm$ 0.0017 \\
& 64 & 0.839 $\pm$ 0.0055 & 0.490 $\pm$ 0.0027 \\

\midrule
\multirow{3}{*}{MLP}
& 32  & 0.885 $\pm$ 0.0217 & 0.501 $\pm$ 0.0200 \\
& 64  & 0.891 $\pm$ 0.0120 & 0.498 $\pm$ 0.0159 \\
& 128 & 0.891 $\pm$ 0.0098 & 0.499 $\pm$ 0.0092 \\

\midrule
\multirow{3}{*}{Transformer}
& 32 & 0.875 $\pm$ 0.0234 & 0.478 $\pm$ 0.0230 \\
& 48 & 0.874 $\pm$ 0.0190 & 0.476 $\pm$ 0.0195 \\
& 64 & 0.869 $\pm$ 0.0222 & 0.486 $\pm$ 0.0045 \\

\bottomrule
\end{tabular}}
\caption{AUC comparison of GraphLeak using distribution-aligned and distribution-mismatched auxiliary data on MIMIC-III.}
\label{tab:real_kg_syn_diag}
\end{table}

\subsection{B. Performance Under Patient-Level Recovery}
To evaluate the reconstructed records, we complement AUC with patient-level F1 scores, as AUC alone does not fully capture recovery accuracy at the individual-patient level. Specifically, we compute pairwise F1 scores between all reconstructed and ground-truth records and use the Hungarian algorithm to find the one-to-one assignment that maximizes the total F1 score. We then report the mean F1 score over the matched pairs. For these experiments, we also augment the attack objective with an \(L_1\) sparsity penalty to encourage sparse reconstructions. Table~\ref{tab:f1} compares the patient-level recovery performance of different attack methods on MIMIC-III using MLP-based networks. SPOT consistently achieves the best performance among the evaluated approaches. At batch sizes of 32, 64, and 128, SPOT achieves scores of 0.9735, 0.9216, and 0.8362, corresponding to relative improvements of 3.45\%, 7.95\%, and 49.80\% over the strongest baseline, respectively.

\begin{table}[t]
\centering
\resizebox{\columnwidth}{!}{
\begin{tabular}{c| cccccc}
\toprule
Batch size & DLG & IG & TAG & GraphLeak & SPOT+$L_1$ (Ours) \\
\midrule
32  & 0.9388 & 0.4574 & 0.9410 & 0.7809 & \textbf{0.9735} \\
64  & 0.8537 & 0.3180 & 0.8274 & 0.5863 & \textbf{0.9216} \\
128 & 0.5582 & 0.2623 & 0.5481 & 0.3656 & \textbf{0.8362} \\
\bottomrule
\end{tabular}}
\caption{Attack performance evaluated using F1 scores. SPOT+\(L_1\) denotes a variant of SPOT incorporating an \(L_1\) sparsity penalty to encourage sparse reconstructions.}
\label{tab:f1}
\end{table}

\begin{table}[t]
\centering
\resizebox{0.8\columnwidth}{!}{
\begin{tabular}{c|c|cc}
\toprule
Dataset & Batch & Diagnosis & Procedure \\
\midrule
\multirow{3}{*}{MIMIC-III}
& 256  & 0.815 $\pm$ 0.0030 & 0.918 $\pm$ 0.0095 \\
& 512  & 0.774 $\pm$ 0.0053 & 0.892 $\pm$ 0.0052 \\
& 1024 & 0.727 $\pm$ 0.0025 & 0.861 $\pm$ 0.0061 \\
\midrule
\multirow{3}{*}{eICU}
& 256  & 0.843 $\pm$ 0.0102 & -- \\
& 512  & 0.791 $\pm$ 0.0060 & -- \\
& 1024 & 0.732 $\pm$ 0.0068 & -- \\
\bottomrule
\end{tabular}}
\caption{Performance of SPOT under larger batch sizes on the MIMIC-III and eICU datasets.}
\label{tab:more_batch_size}
\end{table}



\subsection{C. Performance under Larger Batch Sizes}
\label{sec:more-batchsize}
To evaluate the scalability of our gradient inversion attack in more realistic federated learning scenarios, we conducted additional experiments with significantly larger batch sizes on the MIMIC-III dataset and eICU dataset. Table \ref{tab:more_batch_size} demonstrate that increasing the batch size leads to a gradual performance degradation, as the aggregated gradients contain less sample-specific information. Nevertheless, the degradation is relatively small, and SPOT remains effective even with large batch sizes. In particular, the attack achieves meaningful reconstruction performance at a batch size of 128. 

To assess SPOT’s practical feasibility, we compare its runtime and memory usage with those of GraphLeak, the strongest baseline, at a batch size of 1,024. SPOT completes the attack in 162.08 s, using 1,331.11 MiB of CPU memory and 308.03 MiB of GPU memory. GraphLeak requires 162.51 s, 1,252.73 MiB of CPU memory, and 308.44 MiB of GPU memory. These results demonstrate that SPOT can operate on batches of 1,024 samples with comparable runtime and GPU memory requirements and a modest 6.3\% increase in CPU memory usage, supporting its practical feasibility.

    
    

\subsection{D. Additional Analysis of the Transformer Model}

In the Transformer model, the learnable embedding layer directly applies a feature-wise linear mapping to the multi-hot input, \(z_{b,j,k}=x_{b,j}E_{j,k}\). By the chain rule, its gradients are given by
\(
\frac{\partial L}{\partial E_{j,k}}
=
\sum_b x_{b,j}\frac{\partial L}{\partial z_{b,j,k}}.
\)
Consequently, a nonzero gradient for a feature’s embedding indicates that the feature is present in at least one sample in the batch, enabling batch-level inference of feature presence.

\end{document}